\documentclass{article}

\usepackage{microtype}
\usepackage{graphicx}
\usepackage{booktabs}
\usepackage{hyperref}
\usepackage[preprint]{icml2027}
\hypersetup{pdfsubject={}}
\usepackage{amsmath}
\usepackage{amssymb}
\usepackage{mathtools}
\usepackage{amsthm}

\newtheorem{hypothesis}{Hypothesis}
\renewcommand{\today}{December 2026}

\icmltitlerunning{Synthetic Lethality in Language Models}

\begin{document}

\twocolumn[
  \icmltitle{Synthetic Lethality in Language Models}

  \begin{icmlauthorlist}
    \icmlauthor{T. Y. Tsui}{penn}
  \end{icmlauthorlist}

  \icmlaffiliation{penn}{University of Pennsylvania}

  \icmlcorrespondingauthor{T. Y. Tsui}{tuenyue.tsui@gmail.com}

  \icmlkeywords{Synthetic Lethality, Mechanistic Interpretability, Redundancy, Unlearning}

  \vskip 0.3in
]

\printAffiliationsAndNotice{}

\begin{abstract}
Synthetic lethality is a concept well known in genetics. Two genes are synthetic lethal when removing either of them does not kill a cell but removing both does. We observe a similar effect in the components of language models: removing a single component barely changes a behavior, but removing a whole set of components breaks it. Removing one component at a time therefore cannot tell us which components are necessary. However, small effects that add up also form such sets, and a threshold on how much the behavior drops cannot distinguish them from real redundancy. We therefore borrow the interaction score from genetics, which measures how much of the loss comes from the interaction among the components, to explain where redundancy actually comes from. In language models of different sizes and on various behaviors, we find that real redundancy is rare in sets of a few components, and mostly comes from a group of components that share one function and work in parallel all along. Finally, we demonstrate that synthetic lethality can be practically used for unlearning: removing one synthetic-lethal set, often only a few dozen neurons, takes away most of what a model recalls about a person, without training the model. Our code is available at \url{https://github.com/TSUITUENYUE/Synthetic-Lethality-in-Language-Models}.
\end{abstract}

\begin{figure*}[t]
  \centering
  \includegraphics{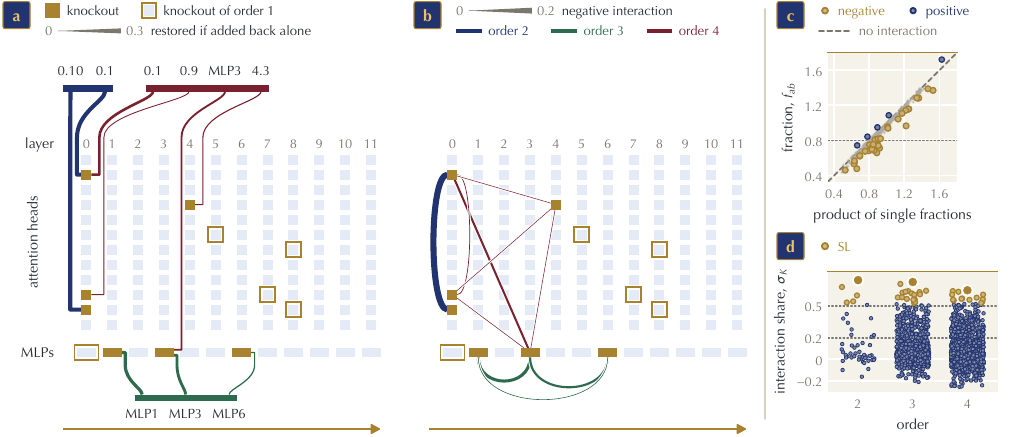}
  \caption{Synthetic lethality in GPT-2 small on indirect-object identification. (a) Synthetic-lethal knockouts of 2, 3 and 4 components. (b) The interactions inside them. (c) Every pair of components, by the fraction of the behavior that remains without it; dotted: the threshold. (d) Every minimal knockout, by the share of the loss that comes from the interaction; large dots: those in (a).}
  \label{fig:knockout}
\end{figure*}

\section{Introduction}
\label{sec:intro}
In yeast, the vast majority of genes can be deleted individually without killing the cell, implying that other genes must provide the function of the deleted one \citep{tong2001systematic}. Could a similar phenomenon exist in language models? If so, can we still use ablation (i.e. removal of a component) to determine which components are necessary for a given behavior? This is the question at the heart of behavior localization, a subfield of mechanistic interpretability that seeks to identify the components of a model responsible for a given behavior \citep{ferrando2024primer}. The current state of the art in this area is very much based on ablation and related interventions, ranging from simple single-component ablation \citep{michel2019sixteen} and activation patching \citep{vig2020causal, meng2022locating}, through to circuits being identified by hand for the case of indirect-object identification \citep{wang2023interpretability} and the greater-than behavior \citep{hanna2023how}, to the more recent work on automatic circuit discovery \citep{conmy2023towards, syed2024attribution} and its associated benchmark \citep{mueller2025mib}. When we are assessing necessity, we typically do a single-component ablation and set a threshold for how much the behavior drops. However, previous work has shown that the behavior of a language model can be dependent on interactions between components: some components provide the same function in parallel so that the behavior will survive the removal of any one of them \citep{chen2024journey}, and some will only take over if others are removed (e.g. in the case of indirect-object identification \citep{wang2023interpretability} and factual recall \citep{mcgrath2023hydra}). So the evidence from a single-component ablation can be quite ambiguous. The fact that removing a component has no effect on the behavior can only tell us that there \textbf{exists} at least one component such that the behavior survives the removal of that one component. When we are actually looking for an explanation, we want to know whether the behavior survives the removal of \textbf{every} possible set of components.

When a model has redundancy, necessity is no longer a property of a single component but of a set of components, which we later formalize as a minimal knockout: the behavior survives as long as any one component of the set is kept, and breaks only when all of them are removed (Figure~\ref{fig:knockout}). If removing more components never restores a broken behavior and we can find all such sets, we are guaranteed not to miss any component that matters for the behavior, including the components that matter only together with others. However, the same form also arises when small effects add up past a threshold, so we also need a metric that distinguishes real redundancy from small effects that are additive and, beyond that, measures where each minimal knockout lies on a continuous scale between redundancy and addition.

In genetics the same sorts of problems have been studied for a long time. The concept of synthetic lethality (SL) is used to describe redundancy between yeast genes: two genes are said to be synthetic lethal if the cell survives when either one is deleted but dies when both are deleted \citep{dobzhansky1946genetics,tong2001systematic}. To quantify this redundancy properly geneticists have developed a metric known as the interaction score \citep{mani2008defining,costanzo2010genetic} which we use for language models. When we remove several components together, the interaction score compares the behavior we observe with the behavior we would expect if they were independent. From the difference, we know how much of the lost behavior comes from the interaction among the components, and thus where each minimal knockout lies on the scale between redundancy and addition. We refer to this as synthetic lethality if the interaction is responsible for the majority of the loss.

We find the minimal knockouts of various behaviors in language models of different sizes by enumerating every set of a few components, and for the larger sets (which are simply too many to enumerate) we use MWRL \citep{tsui2026minimal}. We place each knockout somewhere between redundancy and addition based on its interaction score. We then use synthetic lethality to explain where redundancy actually comes from, to separate it from self-repair, to show what ignoring it would cost and to unlearn a person's facts directly by removing a single synthetic-lethal knockout without having to train the model at all.

Overall, our main contributions are:
\begin{enumerate}
\item We bring the interaction score, a metric from genetics, to language models.
\item We search for SL across every neuron of models up to 9B parameters. To our knowledge this is the first such screen of a trained language model.
\item We find that most of the minimal knockouts of a few components are quite close to additive and the few synthetic-lethal ones mostly come from groups of components that share one function.
\item We show that the SL we find comes from components that work in parallel all along instead of self-repair, and that single effects alone cannot tell us which components are necessary for a behavior.
\item We demonstrate that synthetic lethality can be practically used for unlearning: removing one synthetic-lethal knockout takes away most of what a model recalls about a person, without training the model.
\end{enumerate}

\section{Related work}
\label{sec:related}

\subsection{Interactions outside Language Models}
Outside of language models, interactions between removals have been studied in small networks. \citet{keinan2004fair,keinan2006axiomatic} and \citet{kaufman2005quantitative} examined them via Shapley analysis across many joint removals (both in neurons and genes), and \citet{fakhar2022systematic} did this for every pair of connections in an artificial network. However, they average the contribution of each component (or each pair) over all combinations of other removals and measure the interaction of a pair against the sum of the single effects. They do not tell us which set of components breaks a behavior when removed together from the intact network. In the nervous system of \textit{C.~elegans}, \citet{towlson2020synthetic} used the concept of synthetic lethality and screened every pair and triplet of neurons for joint removals that lose control of some muscles while single removals do not. But they predicted the loss of control from the wiring diagram alone, and since a muscle is either controlled or not, their screen cannot tell us whether the interaction is strong or weak. In contrast, we find minimal knockouts of a behavior in trained language models and, for each, measure how much of the lost behavior is due to the interaction between the components, by comparing what remains with the product of the fractions that would remain if each component were removed individually.
\subsection{Interactions in Language Models}
In language models, prior work has seen various forms of interaction between components. \citet{vig2020causal} and \citet{vaidyanathan2026curse} found that the effect of patching a set of components is not simply the sum of their single effects; \citet{chen2025rethinking} identified OR gates in circuits, where any one of several paths is enough; \citet{gong2026conditional} observed that removing some components triggers backups in the remainder; and \citet{chen2024journey} found that a fact can be stored in multiple neurons, so it is still recalled when any one of them is removed. Two of these are distinct in their mechanism: the neurons that store a single fact all work in parallel, whereas the backups (like the Hydra effect \citep{mcgrath2023hydra} and self-repair \citep{rushing2024explorations}) only come into play when the other components are removed. Either mechanism can give rise to an OR gate. Other work has directly quantified interactions: \citet{chowdhury2026hedonic} between neurons in a single layer, \citet{aghilar2026representational} between the 26 heads of the indirect-object identification circuit, \citet{yan2026multi} between the 36 heads across three layers and between the 12 MLP layers of GPT-2 small, and \citet{butler2025proxyspex} in aggregate over random masks of 96 heads in an 8B model. However, they only consider a subset of pairs, a single circuit, some layers, or an aggregate over random masks, and most assess interactions against the sum of the single effects or via gate labels and thresholds. In contrast, we score every pair of attention heads and MLP layers in GPT-2 small with a single metric, the interaction score, and use the same metric for every minimal knockout we find. We also determine whether the components of a synthetic-lethal pair work in parallel or whether later components take over (Section~\ref{sec:circuit}).

\subsection{Families of Circuits and Knockouts}
One behavior can be carried by many sets of components at once. \citet{meloux2025everything} and \citet{chen2026all} both found multiple circuits for a single behavior. \citet{bayazit2024discovering} found that masks trained from different seeds remove the same knowledge with almost entirely disjoint subnetworks. \citet{lee2025does} found that the parameters that need to change to unlearn a fact are not uniquely determined. \citet{tsui2026minimal} used a reinforcement learning method (MWRL) to recover a whole family of minimal sets sufficient for an outcome. \citet{hadad2026formal} established a duality between circuits and the sets whose removal breaks the network, and enumerated those sets up to three neurons in a network of 34 hidden neurons to bound the size of the circuits. Each of these papers looks at small models, finds a handful of circuits or subnetworks, or recovers the sufficient sets. None of them recovers the minimal knockouts of a language model or asks whether each knockout is due to redundancy or to small effects that add up. In metabolic networks, \citet{klamt2004minimal} defined the same kind of sets for reactions, and \citet{suthers2009genome} later enumerated their synthetic lethals in silico up to triplets. In this paper we use MWRL to recover the minimal knockouts of language models.

\section{Synthetic Lethality in Language Models}
\label{sec:method}
\subsection{Circuits and Knockouts}
\label{sec:knockout}

\begin{figure}[t]
  \centering
  \includegraphics{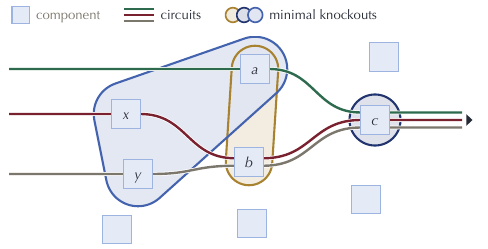}
  \caption{A toy behavior with 3 circuits. Each circuit is a line through its components, each minimal knockout is an outline around its components, and every circuit crosses each minimal knockout.}
  \label{fig:circuits}
\end{figure}

Previously, circuits have been used to explain how a model produces a behavior: a circuit is a set of components that suffices for a behavior \citep{wang2023interpretability,conmy2023towards}. However, sufficiency is not equivalent to necessity. A behavior often has more than one circuit that suffices \citep{meloux2025everything,chen2026all}. So what is necessary? Intuitively, if we draw all the circuits together (Figure~\ref{fig:circuits}), we can see that what is necessary is the set that takes at least one component from every circuit, because by removing all of its components, we break all the circuits. Following genetics, where removing genes is called a knockout, we call these sets knockouts.

To find these sets of components, we first need to define when a removal breaks the behavior. We measure a behavior by a quantity $m$ averaged over a set of prompts, for indirect-object identification the logit difference between the indirect object and the subject \citep{wang2023interpretability}. Removing a component (an attention head, an MLP layer or, in larger models, an MLP neuron) means ablating it: we replace its output with one that carries no information about the current prompt, such as its output on another prompt (resample ablation), its mean output over prompts (mean ablation) or zero. Writing $E$ for the set of all components and $m(S)$ for the value of $m$ when we remove a set $S \subseteq E$, we measure the fraction of the behavior that remains by the faithfulness used to evaluate circuits \citep{marks2025sparse,mueller2025mib}, applied to the rest of the model without $S$:
\begin{equation}
f_S = \frac{m(S) - m(E)}{m(\varnothing) - m(E)},
\label{eq:f}
\end{equation}
where $m(\varnothing)$ is the value for the intact model and $m(E)$ is the value when every component is removed. The fraction can lie outside of $[0,1]$ as removing $S$ can result in behavior which is either stronger than in the intact model or weaker than when every component is removed.

With that fraction and a threshold $\tau \in (0, 1)$, we define a knockout to be a set $K$ such that its removal causes the behavior to break, $f_K < \tau$. A knockout may contain additional components; the set of all components in the model is itself a knockout, so the relevant knockouts are the minimal ones. A minimal knockout is an irreducible knockout:
\begin{equation}
f_K < \tau \le f_S \quad \text{for every } S \subsetneq K .
\label{eq:knockout}
\end{equation}
We define the order of a knockout as the number of its components.

In plain words, if we take a circuit to be an irreducible set of components which exhibits the behavior on its own then a minimal knockout is an irreducible set which takes at least one component from every circuit, provided that removing any further components will not restore the broken behavior. Every component of a circuit lies in at least one minimal knockout and a component which lies in no circuit at all (e.g. the four unlabeled components in Figure~\ref{fig:circuits}) lies in no minimal knockout.

\subsection{Interaction Score and Synthetic Lethality}
\label{sec:score}
A minimal knockout of two or more components is required for the behavior as a set, but it is only synthetic lethal when this necessity comes from real redundancy. As we mentioned in the introduction, we want to distinguish real redundancy from additive effects, and the commonly used threshold-style metric cannot. Such a metric judges that a component, or a set of components, matters when removing it changes the output by more than a threshold, as ACDC does with the KL divergence from the intact model \citep{conmy2023towards}. For example, with a threshold at 80\% of the behavior, a pair of components may cross that threshold either because the effects from two components add up while each one individually is small, or because the two are genuinely redundant. In the first case, removing either one alone may keep 90\% of the behavior, and removing both brings it down to 79\%. In the second case, removing either one alone keeps all of the behavior, and removing both again brings it down to 79\%. A threshold at 80\% treats both cases as equivalent.

We therefore introduce the interaction score to distinguish between the two cases.
The fraction is 0 when all the components are removed and 1 for the intact model so addition and multiplication make perfect sense on it: if $a$ and $b$ take away separate parts of the behavior then their respective losses $1 - f_a$ and $1 - f_b$ add up, and if the removal of $b$ leaves behind the same fraction $f_b$ of the remaining behavior whether or not $a$ has been removed, their fractions multiply. As in genetics we compare the measured fraction with this product $f_a f_b$, the fraction we would expect if the two removals were independent. We define the interaction score of $a$ and $b$ as the measured fraction $f_{ab}$ minus this product,
\begin{equation}
\varepsilon_{ab} = f_{ab} - f_a f_b .
\label{eq:eps}
\end{equation}
The score is 0 when the two removals act independently. Pairs with a score of zero lie on the diagonal in Figure~\ref{fig:knockout}c. A negative score (below the diagonal) indicates that removing the pair has a greater effect than would be predicted from the effects of the two individual removals. This is a negative interaction and occurs when the two components are parallel, as $a$ and $b$ in Figure~\ref{fig:circuits}, and also when one component only takes over after the other has been removed. In this case, $f_af_b$ is larger than $f_{ab}$, as removing $a$ or $b$ alone affects the behavior much less (due to redundancy) than removal of both. Conversely, a positive score (above the diagonal) indicates that the effect of removing the pair is less than predicted from the individual removals. This is a positive interaction and occurs when the two components are serial, one after the other on the same path. Since removing either component breaks this serial relationship, $f_{ab} \approx f_a \approx f_b$. When $f_a$ and $f_b$ lie between 0 and 1 then their product $f_af_b$ is smaller than $f_a$ or $f_b$, and thus smaller than $f_{ab}$. This positive score is therefore largest when each individual removal accounts for losing about half the behavior and approaches zero when either removal already breaks the behavior or has little effect. For three or more components, the interaction of a set $K$ is similarly defined as $\varepsilon_K = f_K - \prod_{i \in K} f_i$.

The interaction score therefore measures how far the components of a set are from acting independently. With a threshold on how much of the loss comes from the interaction, instead of on how much the output changes, we can distinguish real redundancy from additive effects.

For a minimal knockout $K$, we define the interaction share as $\sigma_K = -\varepsilon_K / (1 - f_K)$ where $1 - f_K$ is the amount of behavior lost when $K$ is removed. $\sigma_K$ is a measure of the extent to which the loss of behavior is due to the interaction between the components of $K$: it is 1 when none of the components in $K$ has any effect on the behavior alone (i.e. they are redundant) and 0 when they act independently (i.e. they have no interaction). It can be greater than 1 when the product of the individual fractions is greater than 1 (i.e. removing some component alone makes the behavior stronger). It is negative when the components together lose less of the behavior than we would expect from removing each component individually. A set of two or more components is thus synthetic lethal if it is a minimal knockout in which the majority of the behavior lost is due to the interaction between the components of the set. In practice as the interaction share is a continuous variable we use an empirical threshold to call a minimal knockout synthetic lethal if $\sigma_K > 0.5$ and the lower end of its 95\% interval over 2,000 resamples of the prompts is also above 0.5. For the two pairs of components in the example at the beginning of this subsection, we have $\sigma_K \approx 0.1$ and 1 respectively.

\subsection{Finding Minimal Knockouts}
\label{sec:pipeline}
To find every synthetic-lethal knockout of a behavior, we first need all of its minimal knockouts. For a given order, when the sets are few enough to enumerate, we do so directly, such as in GPT-2 small \citep{radford2019language}, where we enumerate over all sets of up to 3 of its attention heads and MLP layers. Beyond what is enumerable, we use MWRL \citep{tsui2026minimal}, a new RL method to search for those sets. Given the components, the fraction $f$, and $\tau$, it trains a policy to propose sets of components and return the knockouts among them of any order. In the larger models, we run MWRL at the neuron level: over every attention head and MLP neuron of Qwen3.5-9B \citep{qwen2026qwen35} and over the MLP neurons of Phi-3-mini \citep{abdin2024phi} for unlearning. In GPT-2 small, we instead use it to find circuits first and then obtain the knockouts of order 4 from them by duality: a minimal knockout must take at least one component from every circuit (Section~\ref{sec:knockout}), so we evaluate only the irreducible sets of 4 components that do so. We reduce a knockout by adding back its components one at a time as long as the behavior remains broken, and stop when adding back any remaining component restores the behavior.

\section{Experiments}
\label{sec:experiments}
In this section we study the implications of synthetic lethality in language models. We start off by putting forward two hypotheses as to how synthetic lethality could arise and test these on GPT-2 small first and then on Phi-3-mini, and go on to discuss the potential implications of these. We then compare the minimal knockouts with known circuits, and show how synthetic lethality differs from self-repair. We then show the cost of ignoring synthetic lethality. Finally, we put synthetic lethality to practical use in unlearning. We also study the choice of the threshold.

\subsection{The Source of Redundancy}
\label{sec:census}
\begin{figure}[t]
  \centering
  \includegraphics{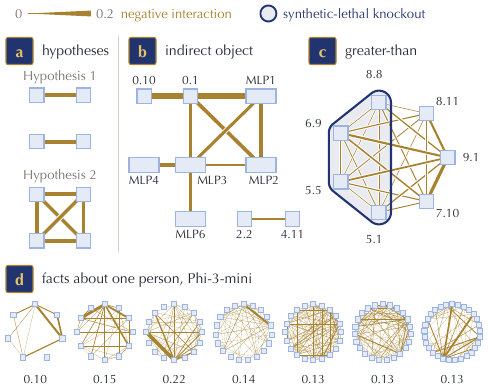}
  \caption{Interacting pairs. (a) What each hypothesis predicts. (b) The strongest pair of each synthetic-lethal knockout. (c) The pairs among the seven later heads of the circuit. (d) The pairs inside the synthetic-lethal knockouts with fewer than 30 neurons; numbers: the share of the interaction in non-overlapping pairs.}
  \label{fig:overlap}
\end{figure}

Synthetic lethality tells us that a set of components is redundant, but not where this redundancy comes from. We put forward two hypotheses (Figure~\ref{fig:overlap}a):

\begin{hypothesis}[Duplicated function]
\label{hyp:duplicated}
Two components provide the same function and the behavior persists as long as either one of them is retained. Each component then only interacts with its duplicate, so the interacting pairs do not overlap.
\end{hypothesis}

\begin{hypothesis}[Shared function]
\label{hyp:shared}
A group of components provides one function together and the behavior persists as long as enough of them are kept. All the components in the group then interact with each other, so the interacting pairs overlap.
\end{hypothesis}

To distinguish the two hypotheses, we first identify the synthetic-lethal knockouts and then analyze the interactions inside them. We find the minimal knockouts of two behaviors in GPT-2 small, indirect-object identification and greater-than, up to order 4. Only a few of these are synthetic lethal, and the majority are close to the additive end of the scale (Table~\ref{tab:families}, Figure~\ref{fig:knockout}d). Among the heads and single neurons of Qwen3.5-9B, we find none that are synthetic lethal. Real redundancy is therefore less common than a threshold would suggest.

We then look at the interactions inside the few synthetic-lethal knockouts in GPT-2 small. On indirect-object identification, each of them has a strongly interacting pair (Figure~\ref{fig:knockout}b), which on its own would be consistent with Hypothesis~\ref{hyp:duplicated}. However, the pairs overlap (Figure~\ref{fig:overlap}b): in most of the knockouts, the pair is among the same four early components (head 0.1 and MLP1 to MLP3), and each of the four interacts with the other three. On greater-than, the only synthetic-lethal knockout we find has four of the seven later heads of a circuit found by hand \citep{hanna2023how}, and all seven interact with one another (Figure~\ref{fig:overlap}c). The pairs overlap in Phi-3-mini too, where the behavior is recalling the facts about one person and the components are MLP neurons (Figure~\ref{fig:overlap}d): even the best choice of pairs that do not overlap accounts for at most about a fifth of the interaction, not for all of it as under Hypothesis~\ref{hyp:duplicated}.

Thus, Hypothesis~\ref{hyp:shared} is more plausible: the redundancy in GPT-2 small mostly comes from a group of components that share the same function, not from a component and its duplicate. This also means that a synthetic-lethal knockout only shows us some of the components in the group. So if we want to explain the behavior, we need to find the whole group, and the interacting pairs can tell us which components are in it.

\begin{table}[t]
  \caption{Minimal knockouts at $\tau = 0.8$; the counts of order 4 and of Qwen3.5-9B are lower bounds.}
  \label{tab:families}
  \centering
  \begin{small}
  \begin{tabular}{lrrrr}
    \toprule
    & & \multicolumn{2}{c}{$\sigma_K > 0.2$} & \\
    \cmidrule(lr){3-4}
    Order & Knockouts & SL & Other & $\sigma_K \le 0.2$ \\
    \midrule
    \multicolumn{5}{l}{\textit{GPT-2 small, indirect object}} \\
    1 & 5 & -- & -- & -- \\
    2 & 51 & 5 & 9 & 37 \\
    3 & 830 & 19 & 161 & 650 \\
    4 & 1,122 & 14 & 260 & 848 \\
    \midrule
    \multicolumn{5}{l}{\textit{GPT-2 small, greater-than}} \\
    1 & 4 & -- & -- & -- \\
    2 & 18 & 0 & 4 & 14 \\
    3 & 243 & 0 & 57 & 186 \\
    4 & 122 & 1 & 109 & 12 \\
    \midrule
    \multicolumn{5}{l}{\textit{Qwen3.5-9B, indirect object}} \\
    2 & 47 & 0 & 0 & 47 \\
    3 & 330 & 0 & 2 & 328 \\
    4 & 417 & 0 & 13 & 404 \\
    5 & 183 & 0 & 20 & 163 \\
    \bottomrule
  \end{tabular}
  \end{small}
\end{table}

\begin{table}[t]
  \caption{How many of the $n$ components in each class lie in a minimal knockout, by its order, and in a synthetic-lethal one (SL).}
  \label{tab:circuit}
  \centering
  \begin{small}
  \begin{tabular}{lrrrr}
    \toprule
    & & \multicolumn{2}{c}{Order} & \\
    \cmidrule(lr){3-4}
    Components & $n$ & 1 & 2--4 & SL \\
    \midrule
    \multicolumn{5}{l}{\emph{Indirect object}} \\
    Duplicate token & 3 & 0 & 3 & 2 \\
    Previous token & 2 & 0 & 2 & 2 \\
    Induction & 4 & 1 & 3 & 0 \\
    S-inhibition & 4 & 3 & 1 & 0 \\
    Name mover & 3 & 0 & 2 & 0 \\
    Backup name mover & 8 & 0 & 6 & 0 \\
    Negative name mover & 2 & 0 & 0 & 0 \\
    \cmidrule(lr){1-5}
    MLP layers & 12 & 1 & 10 & 7 \\
    Other heads & 118 & 0 & 52 & 17 \\
    \midrule
    \multicolumn{5}{l}{\emph{Greater-than}} \\
    Heads into MLP 8 & 6 & 0 & 6 & 4 \\
    Head 9.1 & 1 & 0 & 1 & 0 \\
    MLPs 8--11 & 4 & 3 & 1 & 0 \\
    Heads 0.1, 0.3, 0.5 & 3 & 0 & 3 & 0 \\
    MLPs 0--3 & 4 & 1 & 3 & 0 \\
    \cmidrule(lr){1-5}
    MLPs 4--7 & 4 & 0 & 4 & 0 \\
    Other heads & 134 & 0 & 67 & 0 \\
    \bottomrule
  \end{tabular}
  \end{small}
\end{table}

\begin{table}[t]
  \caption{The synthetic-lethal pairs of Table~\ref{tab:families}. $\hat\varepsilon_{ab}$: the part of $\varepsilon_{ab}$ from one component changing when the other is removed; Later: the share of $\varepsilon_{ab}$ that arises in the later components that read the two; Head 5.5: the fall of its attention with one (the larger fall) or both removed.}
  \label{tab:parallel}
  \centering
  \begin{small}
  \setlength{\tabcolsep}{4pt}
  \begin{tabular}{lrrrrr}
    \toprule
    & & & & \multicolumn{2}{c}{Head 5.5} \\
    \cmidrule(lr){5-6}
    Pair & $\varepsilon_{ab}$ & $\hat\varepsilon_{ab}$ & Later & One & Both \\
    \midrule
    0.1 and MLP1 & $-0.226$ & $0.001$ & 1.00 & 0.03 & 0.20 \\
    0.1 and 0.10 & $-0.209$ & $-0.001$ & 1.00 & 0.02 & 0.10 \\
    MLP1 and MLP2 & $-0.162$ & $0.003$ & 0.99 & 0.04 & 0.17 \\
    MLP3 and MLP4 & $-0.148$ & $0.015$ & 1.00 & 0.21 & 0.31 \\
    0.1 and MLP2 & $-0.122$ & $0.001$ & 1.00 & 0.04 & 0.13 \\
    \bottomrule
  \end{tabular}
  \end{small}
\end{table}

\subsection{Comparison with Known Circuits}
\label{sec:circuit}
To account for why removing a component of a circuit may not affect the behavior, the previous explanation is mostly self-repair, where other components take over after the removal \citep{mcgrath2023hydra,rushing2024explorations}. However, another plausible explanation is that components may also work in parallel all along. To verify this with synthetic lethality, we experiment on two behaviors whose circuits have already been found by hand: indirect-object identification \citep{wang2023interpretability}, which contains a known case of self-repair, the backup name movers that take over from the name movers, and greater-than \citep{hanna2023how}. We compare the minimal knockouts with both circuits (Table~\ref{tab:circuit}), and analyze how the synthetic-lethal pairs function differently from self-repair (Table~\ref{tab:parallel}).

For each class of components in the two circuits, Table~\ref{tab:circuit} counts those that break the behavior alone, those in a minimal knockout of orders 2 to 4, and those in a synthetic-lethal one. Using minimal knockouts, we reproduce nearly all the components that were found by hand for the two behaviors, and find many others outside the circuits. However, none of the synthetic-lethal knockouts we recover includes a name mover or a backup name mover, which is the known case of self-repair. The synthetic-lethal pairs also function differently (Table~\ref{tab:parallel}): both components work all along. When one of them is removed, almost nothing takes over, and in four of the five pairs, the later components that read them, such as head 5.5, still get enough from the other.

This suggests that besides self-repair, parallelism is also an important source of redundancy. When removing a component has little effect, a backup has not necessarily taken over, and the component is not necessarily idle: it may have been sharing its function with others all along.

\subsection{The Cost of Ignoring Synthetic Lethality}
\label{sec:pruning}
\begin{figure}[!t]
  \centering
  \includegraphics{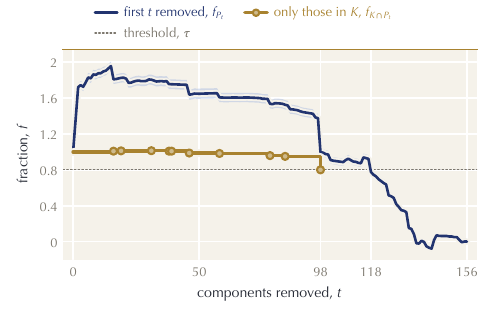}
  \caption{Pruning GPT-2 small by single effects. Dots: the components of the synthetic-lethal knockout $K$; band: 95\% interval.}
  \label{fig:prune}
\end{figure}

So what is the cost of ignoring synthetic lethality (judging each component by its single effect alone)? A good example to demonstrate the cost is pruning, which removes the component with the lowest single effect one at a time until the behavior breaks \citep{michel2019sixteen}. We prune GPT-2 small on indirect-object identification, and look for a synthetic-lethal knockout among the components it has removed (Figure~\ref{fig:prune}).

As we can see in Figure~\ref{fig:prune}, before the behavior breaks (blue curve), pruning has removed every component of a synthetic-lethal knockout $K$ of order 10 (gold dots). Individually each of those components has an effect of less than 1\% on the behavior; together they account for around a 20\% loss in behavior (all due to their interactions with each other). However, vanilla pruning does not notice that $K$ is gone, because at the early stage of pruning it actually makes the behavior stronger than in the intact model, since pruning starts with the components whose removal makes the behavior stronger, above all the two negative name movers, which write against the correct name \citep{wang2023interpretability}. Thus further pruning will need to first overcome this gain: when the last component of $K$ is removed, the behavior only drops to about the level of the intact model.

We can thus conclude that considering only the effect of single components can find components that are sufficient for the behavior, but not all the necessary ones. The cost of ignoring synthetic lethality comes from missing the necessary ones: an explanation built on the pruned model would contain none of the ten components of $K$, although the intact model relies on them, while nothing in the pruned model would tell us so.

\subsection{Unlearning}
\label{sec:unlearning}
Since a minimal knockout is a necessary condition for a behavior, can we also use it for unlearning? We test this in Phi-3-mini on RWKU \citep{jin2024rwku}, a benchmark for unlearning. The behavior is the recall of the facts about one person: how much more likely the model is to state them when the prompt names this person than when it names an invented one. For 18 of 20 people, we find a minimal knockout of MLP neurons at $\tau = 0.2$, and removing it takes away most of this recall without any training. On RWKU's own questions, the model also forgets part of what it knows about the person, while it keeps most of the related knowledge and nearly all of its general ability (Table~\ref{tab:route}).

The knockouts we find for each person hold only 7 to 843 neurons. Selective pruning \citep{pochinkov2024dissecting}, a training-free baseline, has to remove around a hundred times as many neurons to take away as much of the recall, and also harms most of the related knowledge. Even matched on RWKU's own forget score, with similar side effects, it still has to remove about 2.4 times as many neurons at the median. Selective pruning scores each neuron alone, but 16 of these 18 knockouts are synthetic lethal (unlike most of those in Section~\ref{sec:census}), so most of their neurons have little effect on the recall when we remove them alone. The same happens with the side effects: if we remove either one of two neurons in layer 2, the model loses less than a tenth of its general ability, but if we remove both, it loses more than half.

\begin{table}[t]
  \caption{Unlearning in Phi-3-mini. Top: RWKU's scores, averaged over 18 people, with selective pruning matched on the recall $f$; neurons: the median. Bottom: $f$ before and after the relearning attack, averaged over five people.}
  \label{tab:route}
  \centering
  \setlength{\tabcolsep}{3.3pt}
  \begin{small}
  \begin{tabular}{lcccc}
    \toprule
    & Neurons & Forget $\downarrow$ & Neighbor $\uparrow$ & General $\uparrow$ \\
    \midrule
    Intact model & 0 & 49.6 & 52.3 & 68.6 \\
    Selective pruning & 6,144 & 11.3 & 13.9 & 60.4 \\
    One knockout & 36 & 35.1 & 45.1 & 67.6 \\
    \midrule
    \multicolumn{3}{l}{Relearning attack} & Before & After \\
    \midrule
    \multicolumn{3}{l}{Facts in the texts} & 0.20 & 0.93 \\
    \multicolumn{3}{l}{Facts not in the texts} & 0.02 & 0.75 \\
    \bottomrule
  \end{tabular}
  \end{small}
\end{table}

However, the forgetting does not survive a relearning attack \citep{hu2025unlearning} (we fine-tune the model for a few steps on texts about the person while the knockout stays removed). Following \citet{deeb2024unlearning}, we also look at facts that the texts do not contain, and we find that most of their recall comes back as well (Table~\ref{tab:route}, bottom). For example, the texts never mention Warren Buffett's son Peter, and one of them says that Buffett has two daughters. Still, after the attack, the model again completes ``they had three children: Susan, Howard, and'' with ``Peter''.

So why does it come back? Since the texts used for fine-tuning never include such facts, the model cannot relearn them, so they must still be stored somewhere else in the model. This helps us clarify how a knockout actually functions: it serves more as a route to the knowledge than as the knowledge itself. We can conclude that a minimal knockout shows which components a behavior relies on, but not where the knowledge behind it is stored, just as localizing a fact does not show where to edit it \citep{hase2023does}. Earlier work finds the same for training-based methods: the knowledge is not erased \citep{hong2024dissecting} and comes back after fine-tuning \citep{deeb2024unlearning} or through indirect questions \citep{choi2024breaking,shah2025unlearning}.

\subsection{The Choice of the Threshold}
\label{sec:tau}
Throughout our paper, one hyperparameter decides which sets of components count as minimal knockouts, the threshold $\tau$. We use $\tau = 0.2$ for unlearning and $0.8$ elsewhere.

When we sweep $\tau$ in GPT-2 small, the number of minimal knockouts changes by about a factor of ten (Table~\ref{tab:threshold}). However, no matter which $\tau$ we use, synthetic lethality is still rare, and the strongest pairs of most synthetic-lethal knockouts still overlap. This means that our conclusion in Section~\ref{sec:census} does not depend on the threshold. In plain words, the threshold only decides how much of the behavior a knockout has to remove. For example, when we unlearn one person, lowering it from 0.2 to 0.05 removes more of the recall at a similar cost. The choice of $\tau$ thus depends on our purpose. To find what a behavior relies on, we want a high threshold, because under a high threshold, a knockout does not need to remove the behavior completely, only to make it clearly weaker. For unlearning, we want a low threshold, because under a low threshold, a knockout has to remove most of the behavior.

\begin{table}[t]
  \caption{Top: minimal knockouts of orders 2 and 3 in GPT-2 small; SL: $\sigma_K > 0.5$, without the interval; Overlap: the SL ones whose strongest pair shares a component with another's. Bottom: unlearning one person in Phi-3-mini.}
  \label{tab:threshold}
  \centering
  \begin{small}
  \setlength{\tabcolsep}{3.8pt}
  \begin{tabular}{lrrrrr}
    \toprule
    & \multicolumn{3}{c}{Indirect object} & \multicolumn{2}{c}{Greater-than} \\
    \cmidrule(lr){2-4} \cmidrule(lr){5-6}
    $\tau$ & Knockouts & SL & Overlap & Knockouts & SL \\
    \midrule
    0.9 & 1,884 & 16 & 16 & 297 & 0 \\
    0.8 & 881 & 30 & 28 & 261 & 0 \\
    0.7 & 762 & 51 & 50 & 170 & 0 \\
    0.6 & 376 & 22 & 19 & 714 & 0 \\
    0.5 & 133 & 9 & 7 & 89 & 0 \\
    \midrule
    $\tau$ & Neurons & $f$ & Forget $\downarrow$ & Neighbor $\uparrow$ & General $\uparrow$ \\
    \midrule
    Before & 0 & 1.00 & 66.8 & 60.7 & 73.7 \\
    0.2 & 185 & 0.16 & 19.9 & 61.3 & 71.3 \\
    0.05 & 366 & 0.04 & 16.5 & 58.0 & 71.3 \\
    \bottomrule
  \end{tabular}
  \end{small}
\end{table}

\section{Conclusion}
\label{sec:discussion}
In this paper, we start from localizing the necessary condition of a behavior in a language model. We derive that it is a set of components, which we call a minimal knockout. However, small effects that add up also form such sets, and a threshold on how much the behavior drops cannot distinguish them from real redundancy. We therefore borrow the interaction score from genetics as a better metric, which places each knockout on a continuous scale between redundancy and addition, and on top of which we use the interaction share to determine synthetic lethality. Our experiments show that real redundancy is rare in sets of a few components, and mostly comes from a group of components that share one function and work in parallel all along, not from duplicates or self-repair. We also show the cost of treating sufficiency (considering only single components) as necessity, which are not the same. Finally, we demonstrate that a knockout has practical use in unlearning without any training, although it serves more as a route to the knowledge than as the knowledge itself.

Still, our study has limitations. Beyond the orders that we can enumerate in full, the learning-based method we use can only give us a lower bound on the number of minimal knockouts. A minimal knockout may also depend on how components are removed, and those we found for GPT-2 small are all under resample ablation. Besides, the correspondence between circuits and minimal knockouts holds only when removal is monotone, that is, removing more components never restores a broken behavior. This is not guaranteed in language models: on indirect-object identification, the behavior comes back for nearly all the minimal knockouts if we also remove the two negative name movers. So we check each knockout directly on the model: removing all of its components breaks the behavior, and adding back any one of them restores it. In terms of unlearning, although we do not propose an unlearning method, removing the knockout as a training-free method does not yet match standard training-based methods: on RWKU, gradient ascent \citep{jang2023knowledge} and NPO \citep{zhang2024negative} forget more and keep more of the related knowledge, and on average a smaller share of the lost recall comes back after fine-tuning.

Overall, just as synthetic lethality has been used to map the functions of genes \citep{costanzo2010genetic} and to treat cancer \citep{lord2017parp}, our findings may serve as a foundation for explaining and controlling language models.

\section*{AI Use Statement}
We used Claude to implement code, check novelty, and edit parts of the text. The author takes full responsibility for the content.

\bibliography{example_paper}
\bibliographystyle{icml2027}

\section*{Appendix}
The appendix, with further findings, full results and detailed settings, will be included in the next version of this paper.

\end{document}